\documentclass[conference,a4paper]{IEEEtran}
\IEEEoverridecommandlockouts
\usepackage{cite}
\usepackage{amsmath,amssymb,amsfonts}
\usepackage{algorithmic}
\usepackage{graphicx}
\usepackage{textcomp}
\usepackage{tabularx}
\usepackage{booktabs}
\usepackage{array}
\newcolumntype{M}[1]{>{\centering\arraybackslash}m{#1}}
\usepackage{tabularx}
\newcolumntype{Y}{>{\centering\arraybackslash}X}
\makeatletter
\newcommand*{\rom}[1]{\expandafter\@slowromancap\romannumeral #1@}
\makeatother
\usepackage{algorithm, algorithmic}
\usepackage{mathtools}
\usepackage{amsmath}
\usepackage{amssymb}
\usepackage{cite}
\usepackage{threeparttable}
\usepackage{calc}
\usepackage[table]{xcolor}

\usepackage{textgreek}
\usepackage{booktabs}
\usepackage{siunitx}
\usepackage{array}
\usepackage{balance}

\newcolumntype{L}{>{\phantom{$\mathbin{-}$}$}l<{$}}

\newcolumntype{N}{@{}m{0pt}@{}}
\usepackage{url}
\usepackage{hyperref}
\usepackage{makecell}
\usepackage{enumitem}
\usepackage{ragged2e} % For full justification of table
\usepackage{multirow}

\def\BibTeX{{\rm B\kern-.05em{\sc i\kern-.025em b}\kern-.08em
    T\kern-.1667em\lower.7ex\hbox{E}\kern-.125emX}}

\begin{document}

\title{\textbf{RaPID}: A Zero-Shot \textbf{Ra}diation \textbf{P}attern Surrogate Model Using Artificial \textbf{I}ntelligence for Phased Array Antenna \textbf{D}esign}

\author{
\IEEEauthorblockN{
Mohammed~Ayman~Habib\IEEEauthorrefmark{1},
Yi-Ching~Liao\IEEEauthorrefmark{2},
Natalie~Hicks\IEEEauthorrefmark{1},
Shruti~Chakraborty\IEEEauthorrefmark{2},
Hossein~Naghavi\IEEEauthorrefmark{2},\\
Morteza~Fayazi\IEEEauthorrefmark{1}}
\IEEEauthorblockA{
\IEEEauthorrefmark{1}\textit{University of Utah, Salt Lake City, UT, USA} \quad
\IEEEauthorrefmark{2}\textit{University of Washington, Seattle, WA, USA}}
\IEEEauthorblockA{
Emails: \IEEEauthorrefmark{1}\{m.habib, natalie.hicks, m.fayazi\}@utah.edu \quad
\IEEEauthorrefmark{2} \{yliao26, shrutic2, naghavi\}@uw.edu}}

\maketitle
\begin{abstract}
Accurate phased-array antenna design depends on full-wave electromagnetic simulations, whose computational cost increases dramatically with antenna array size. As a result, conventional numerical methods become prohibitively slow for large-scale antenna simulations. Machine Learning (ML) is an established method for replacing expensive and time-consuming numerical simulations in design automation. Most existing ML approaches used as surrogate models for antenna radiation modeling support only a fixed array size. This requires retraining on thousands of expensive simulations if the array size changes. Moreover, they neglect the spurious radiation terms (mutual coupling of antenna elements, feed radiation, array edge radiation, unwanted surface waves), leading to inaccurate radiation pattern prediction. In this paper, we present RaPID, an open-source physics-informed surrogate model that performs zero-shot prediction of radiation patterns for arbitrarily large two-dimensional antenna arrays, trained only on inexpensive small-array data. The proposed method is zero-shot because it predicts the radiation pattern of array sizes that are unseen during training. RaPID employs a physics-based approach that composes the radiation pattern from small sub-arrays' radiation. Moreover, a Convolutional Neural Network (CNN)-based method learns the mutual-coupling across antennas that the physics-based approach misses. The physics-based composition method extrapolates to larger arrays with no additional simulations or retraining, leaving the CNN model to focus on fine-tuning the variations due to mutual coupling. Our results show that RaPID's zero-shot approach enables it to determine the radiation patterns of a 28$\times$28 planar antenna array, despite being trained only on small 6$\times$6 array data, while being 1.2x -- 3.8x more accurate than state-of-the-art methods. Moreover, for several planar antenna sizes, RaPID achieves a 1.2x -- 55.3x reduction in the time needed to procure training data compared to the conventional ML-based approaches. 
\end{abstract}

\begin{IEEEkeywords}
Antenna design automation, radiation pattern, surrogate models, Machine Learning (ML), physics-informed models, zero-shot learning, open-source.
\end{IEEEkeywords}

\section{Introduction}
Planar phased-array antennas are a cornerstone of next-generation wireless and sensing technology. Rapid development in radar~\cite{naghavi2026autodyne, Chen2025, taba2025360}, satellite communications~\cite{Yu2025, Hou2025}, and 5G/6G networks~\cite{Karakuzulu2023AFB} has led to increased demand for higher gain and finer beam-steering resolution. This results in requiring antennas with a larger array size that have the ability to steer a radiation pattern and radiate highly directional beams that concentrate power and energy towards a single user at a time. 

Precisely designing such large-scale antenna arrays requires fast and accurate characterization tools~\cite{taba2023compact}, which remain challenging. Simulation tools generate the expected radiation pattern corresponding to a set of input antenna array excitations. As array sizes continue to increase, the computational cost of evaluating their radiation patterns grows significantly. During the design and calibration process, radiation patterns should be characterized across many beam-steering configurations, making repeated electromagnetic (EM) simulations prohibitively expensive in runtime and memory~\cite{wu2021machine}. The conventional EM simulation tools (\textit{e.g.} Ansys HFSS~\cite{ansys2025hfss}) use a full-wave numerical-based approach, which directly solves Maxwell's equations and captures real-world effects such as mutual coupling between elements, edge effects, and element-level imperfections~\cite{wu2021machine}. 

Analytical methods~\cite{mathworksPhasedArray} are another commonly used approach for array modeling. Although they reduce computational cost, they rely on several simplifying assumptions. Specifically, the antenna elements are assumed to be identical and electromagnetically isolated, such that the mutual coupling between elements is neglected~\cite{balanis2016antenna}. Such assumptions cause the results to deviate from actual scenarios. This trade-off between accuracy and computational time in EM simulation tools and analytical methods limits the rapid and accurate modeling of phased antenna arrays.

\begin{figure}[t]
\centering
\includegraphics[width=\columnwidth]{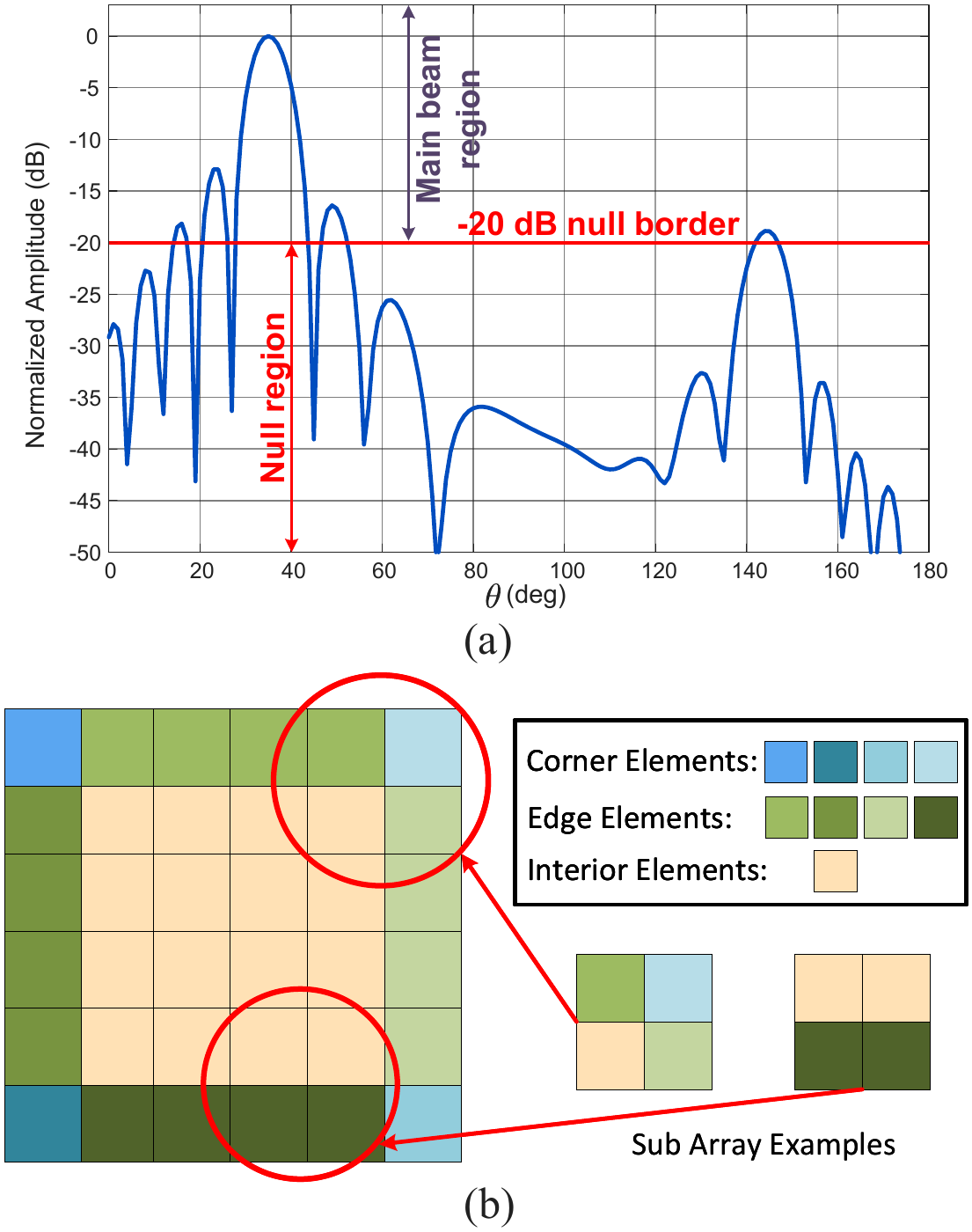}
\caption{(a) An example of a radiation pattern which is segmented into two regions: the main beam and the null region. (b) Antenna elements of a $6\times6$ phased array and their classification into $2\times2$ sub-arrays.}
\label{fig:intro}
\end{figure}

Recent Machine Learning (ML) approaches have explored this direction by learning mappings between antenna excitations, array geometries, and radiation patterns~\cite{kim2020deep,zhou2023twoorder,liu2024attention}. These methods learn an end-to-end map from a fixed-length vector of antenna-element excitations to the full radiation pattern~\cite{zhang2025DNN,Khou2024GAN, fayazi2021}. They typically use EM simulators to generate training data, which becomes significantly more time-consuming as the array size increases. Previous works determine the entire pattern by training on a large dataset collected at a fixed antenna array size. In other words, they do not handle different array sizes, which means that each new antenna array demands a fresh, expensive training set from scratch. Further exacerbating this challenge, larger arrays require more training data to cover the design space, and each sample takes exponentially longer to generate. Thus, larger arrays impose a compounding cost: more training samples, each far more expensive to produce.

To combat the aforementioned limitations, we propose RaPID, an open-source\footnote{\url{https://github.com/medal-ece/RaPID/}} physics-informed surrogate model that performs zero-shot prediction of radiation patterns for arbitrarily large two-dimensional antenna arrays, trained only on inexpensive small-array data. The goals of RaPID are threefold: a) highly accurate antenna radiation pattern modeling; b) zero-shot prediction of full-wave radiation patterns for large planar arrays; c) reduction in time needed to procure training data.

As shown in Fig.~\ref{fig:intro}(a), a radiation pattern comprises the main lobe region and low-amplitude minima of the radiation pattern, the null region. Precise pattern determination is particularly challenging in the null regions, where mutual coupling is most pronounced and significantly distorts the radiation pattern~\cite{wiley2022}. Therefore, RaPID decomposes antenna pattern modeling into two components, enabling a dedicated model to focus specifically on the null regions: (1) a Convolutional Neural Network (CNN)-based model that determines the radiation pattern in the null regions, and (2) a physics-based composition that reconstructs the main-lobe region of the pattern.

Zero-shot prediction across array sizes comes from the physics-based composition approach. RaPID composes the radiation patterns of arbitrarily large antenna arrays using data from $6\times6$ phased arrays. The choice of a $6\times6$ array is motivated by the fact that each antenna element in an array falls into one of three categories: corner, edge, or interior elements, as shown in Fig.~\ref{fig:intro}(b). A $6\times6$ array is the minimum size required to capture the mutual coupling interactions among adjacent elements across these three categories (\textit{e.g.,} corner-to-edge or interior-to-interior). In our physics-based approach, an arbitrarily large array is segmented into sub-arrays (\textit{e.g.,} $2\times2$) that contain these different mutual coupling interactions. The overall radiation pattern of a larger array is synthesized by combining the radiation patterns of the tiled sub-arrays obtained from deconstructing the $6\times6$ phased array.
%TODO_Ayman: Does this make sense? I feel we need something like, therefore, any array independent of its size can be characterized in this regard.
The result is a mutual coupling-aware method that captures the main beam and much of the sidelobe structure of an arbitrarily large array size.

Beyond accuracy and scalability, RaPID reduces the cost of training data acquisition from days to hours. A single full-wave radiation simulation of a large array is expensive, and the computational cost grows steeply with array size. Our zero-shot decomposition approach handles arbitrary-sized arrays without requiring any high-cost full-wave simulation. Radiation-pattern data from $6\times6$ arrays are the only full-wave simulation data needed for our approach. 

To validate our proposed method, RaPID is evaluated at $8\times8$ to $28\times28$ planar array sizes that it has never seen during training. Our zero-shot method uses \textbf{1{,}575} fewer large-array training data samples while achieving \textbf{1.2x -- 3.8x} higher accuracy than the state-of-the-art (SOTA) approaches. Additionally, RaPID achieves a \textbf{1.2x -- 55.3x} reduction in the time needed to procure training data compared to conventional ML-based methods.

The main contributions of this paper can be summarized as follows:
\begin{itemize}[topsep=0pt, itemsep=2pt, leftmargin=*]
    \item An open-source surrogate model that predicts the radiation patterns for large antenna arrays.
    
    \item Achieving 1.2x -- 3.8x higher accuracy compared to SOTA methods while consuming at least 1{,}575 fewer training samples by explicitly accounting for mutual coupling between antenna elements.
    
    \item Zero-shot prediction of full-wave radiation patterns for arbitrarily large planar arrays. 
    
    \item 1.2x -- 55.3x reduction in time needed to procure training data by using physics-based composition.
\end{itemize}

\section{Background}
\subsection{Phased Antenna Array Concepts}
The total radiation pattern, $P(\theta, \phi)$, of a phased antenna array is traditionally defined over a continuous spherical coordinate system, where $\theta$ and $\phi$ represent the elevation and azimuth angles, respectively~\cite{balanis2016antenna}. Under the ideal assumption that all antenna elements are identical and mutually isolated (\textit{i.e.,} each element radiates independently without coupling to its neighbors), $P(\theta,\phi)$ is given by the product of the element factor, $E(\theta, \phi)$, and the array factor, $AF(\theta, \phi)$~\cite{balanis2016antenna, Schelkunoff1943belllabs}:
\begin{equation}
\label{eq:ideal}
    P_{\text{Ideal}}(\theta, \phi) = AF(\theta, \phi) \cdot E(\theta, \phi).
\end{equation}
The element factor represents the isolated element radiation pattern. Moreover, the array factor is a purely geometric and deterministic function of the excitation magnitude and phase applied to each element, the inter-element spacing, and the operating frequency~\cite{mailloux2018phased}. 

In practice, however, this assumption (Eq.~\eqref{eq:ideal}) does not hold. The electromagnetic fields generated by each element induce currents on other elements in the array, a phenomenon known as mutual coupling~\cite{Pozar1994}. Consequently, the excitation and electromagnetic response of each element is affected by the presence and arrangement of the other array elements. Therefore, the classical ideal assumption (Eq.~\eqref{eq:ideal}) no longer accurately captures the array response, which can instead be expressed as~\cite{balanis2016antenna, mailloux2018phased}: 
\begin{equation}
P_{\text{Real}}(\theta, \phi) = P_{\text{Ideal}}(\theta, \phi) + \Delta_{\text{coupling}}(\theta, \phi).
\end{equation}
These perturbations cause the real radiation pattern to deviate from its ideal counterpart, with the largest discrepancies typically occurring in the sidelobe and deep-null regions. Unaccounted mutual coupling in phased arrays can produce loss or scan blindness at specific beam-steering angles~\cite{peters1992}.

\subsection{ML-based Models for Phased Antenna Arrays}
The EM solvers used for antenna array design are matrix-based~\cite{gibson2008} and incur a computational cost of $O(N^3)$ for solving the systems, which scales with the number of array elements~\cite{bass2021}. ML-based techniques have shown promise in improving the speed, accuracy, and efficiency of antenna and RF circuit modeling~\cite{springer, amjad2025, fayazi2023funtom}. A Surrogate Model (SM) is an ML-based model trained to emulate the computationally expensive mapping from antenna excitations to radiation patterns, thereby replacing conventional EM simulators to reduce runtime and computational costs~\cite{sturek2025, Gu2023, brempong2026}. 

SMs have been utilized for fast and efficient radiation pattern predictions~\cite{kim2020deep,zhou2023twoorder,liu2024attention}. However, these require separate large datasets for each array size. Several works aim to decrease dataset size for training a specific array dimension~\cite{Koziel2024, onat2024, zaib2024}. However, these models are rigid and not well suited to antenna design workflows, which typically explore many array sizes and configurations.

A Graph Neural Network (GNN) allows for a single model to generalize across different element counts and layouts~\cite{jin2022cvgnn}. GNNs still require sufficient training data coverage and do not exploit the strong local spatial regularities that a grid-based representation affords. This motivates a CNN-based approach that retains data efficiency while handling the size and geometry variation relevant to array design~\cite{zhang2025DNN, wang2026, dou2025}. A CNN uses kernels (weight matrices) which learn spatial features such as beams, side lobes, and nulls through convolution~\cite{han2022}. Predicting a full radiation pattern is effectively an image-to-image regression task, where the output has roughly the same spatial extent as the input. The CNN-based architecture ~\emph{U-Net} is suitable for this type of problem~\cite{ronneberger2015}. It uses a symmetric encoder-decoder structure that maintains fine spatial detail~\cite{ronneberger2015} and is designed to require less training data than fully-connected architectures~\cite{li2021}. 

\section{Proposed Approach}
\begin{figure}[t]
\centering
\includegraphics[width=\columnwidth]{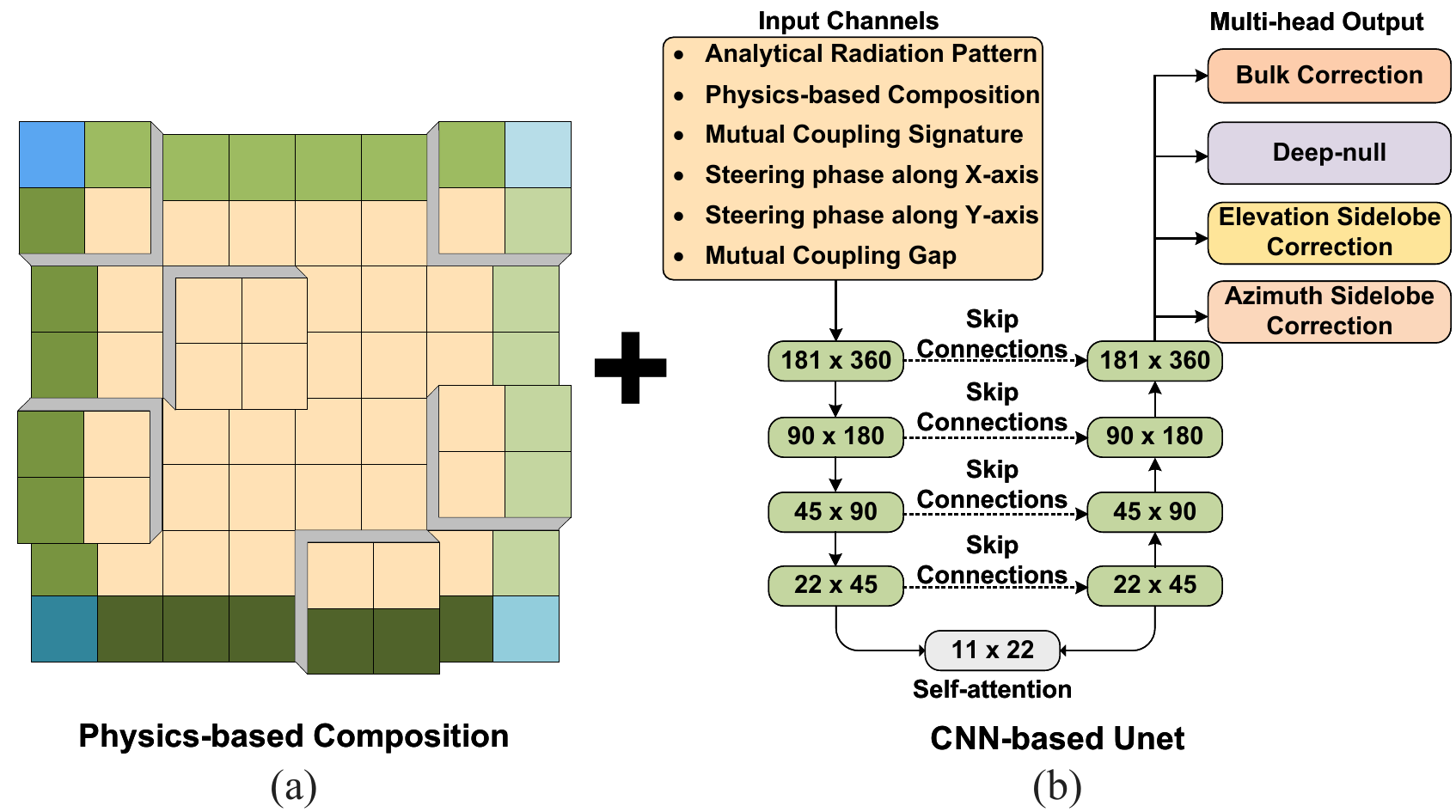}
\caption{RaPID determines the radiation pattern through two stages: (a) Physics-based composition for the main beam region. (b) CNN-based U-Net for null regions.}
\label{fig:main}
\end{figure}

As shown in Fig.~\ref{fig:main}, RaPID consists of two complementary stages: a physics-based composition that reconstructs the main beam region, and a CNN-based model that predicts the radiation pattern in the null regions. In other words, the resultant radiation pattern is the physics composition plus the CNN prediction, which is then normalized using the main-lobe peak as reference.

\subsection{Physics-based Composition}
\begin{figure}[t]
\centering
\includegraphics[width=\columnwidth]{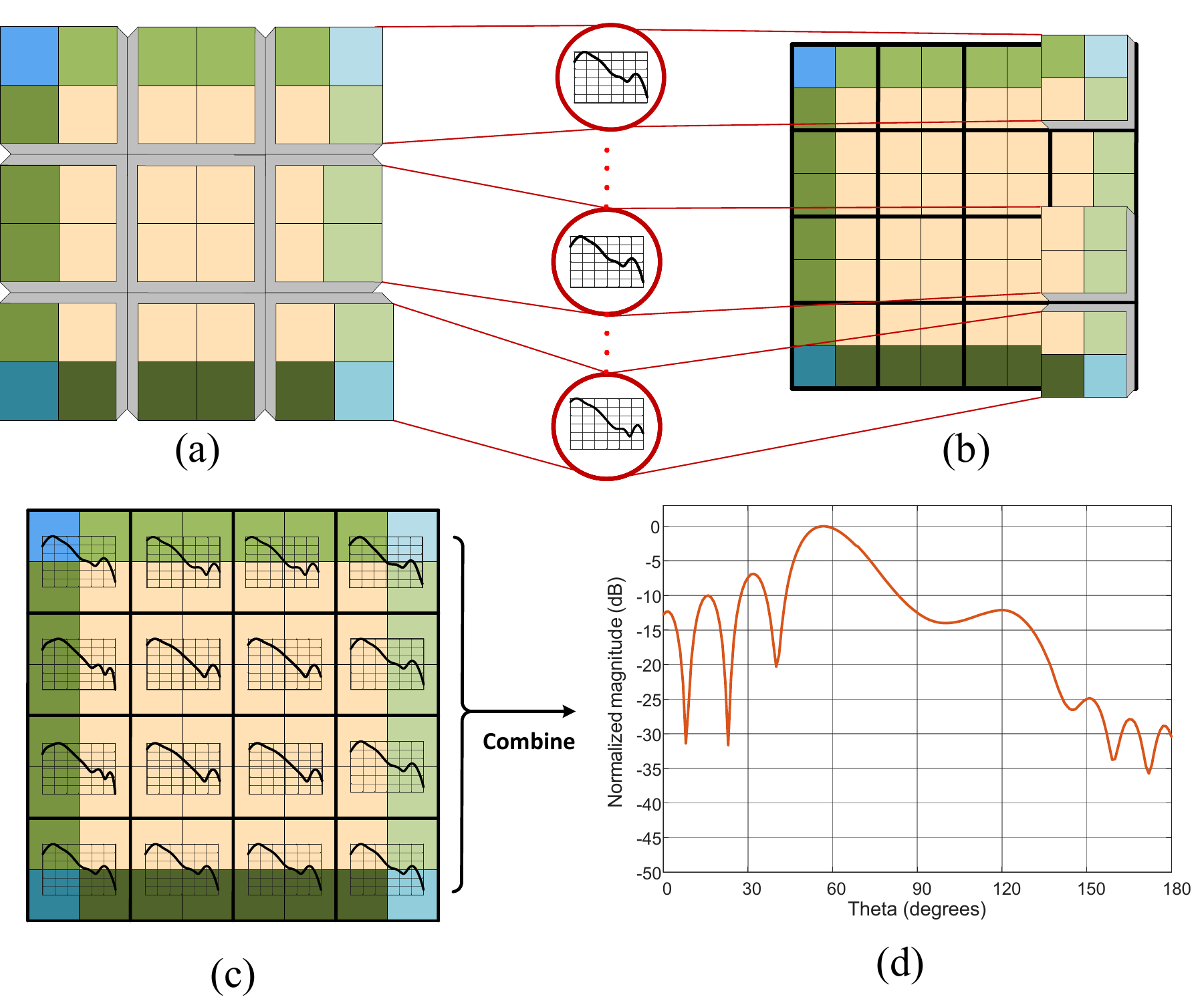}
\caption{Physics-based composition of an $8\times8$ array as an example. (a) A $6\times6$ radiation pattern can be deconstructed into 9 unique $2\times2$ sub-arrays. (b) An $8\times8$ array radiation pattern is constructed using $2\times2$ sub-arrays obtained from deconstructing a $6\times6$ array that contains the same excitations. (c) Each $2\times2$ block is the smallest unit whose radiation accounts for nearest-neighbor mutual coupling. (d) The $8\times8$ physics-based composition on a two-dimensional plane.}
\label{fig:physics_comp}
\end{figure}

As depicted in Fig.~\ref{fig:physics_comp}, RaPID constructs an estimate of the radiation pattern through physics-based composition. The composition handles the radiation pattern of the main-lobe region. Each antenna element is classified into one of three categories: corner, edge, or interior elements (see Fig.~\ref{fig:intro}(b)). To capture all pairwise mutual coupling interactions among these three categories (\textit{e.g.,} corner-to-edge or interior to interior), we require at least a $6\times6$ array. Therefore, decomposing the $6\times6$ array into nine $2\times2$ sub-arrays captures every type of inter-element coupling that contributes to the radiation pattern. 

In order to describe the physics-based composition better, let us consider how to apply it to a  large $8\times8$ array as an example as shown in Fig.~\ref{fig:physics_comp}. An $8\times8$ array contains 16 $2\times2$ sub-arrays. Each of these sub-arrays has a unique radiation pattern. This pattern accounts for mutual coupling due to excitation of antenna elements within the sub-array as well as the effect of the neighboring sub-arrays. To generate this sub-array radiation pattern, we place this sub-array in a $6\times6$ array relative to its position in the $8\times8$ array. By relative position, we mean, for instance, if a sub array is at the corner of the $8\times8$, it would be placed at the corner of a $6\times6$ as well (see Fig.~\ref{fig:physics_comp}). This process is repeated for all unique $2\times2$ sub-arrays. The resultant $2\times2$ sub-array radiation patterns are then combined using Eq.~\eqref{eq:composition} to generate an approximation of the overall $8\times8$ radiation pattern.

\begin{equation}
  \mathbf{E}_{\text{total}}(\theta,\phi)
  = \sum_{b} \mathbf{E}_{b}(\theta,\phi)\,
    \exp\!\big(j\,\psi_{b}(\theta,\phi)\big),
  \label{eq:composition}
\end{equation}
\noindent where,
\begin{equation}
  \psi_{b}(\theta,\phi\big) = \pi \sin\theta \,
    \big(\Delta x_{b}\cos\phi + \Delta y_{b}\sin\phi\big)
    + \Delta x_{b}\,\delta_{x} + \Delta y_{b}\,\delta_{y}.
  \label{eq:phase}
\end{equation}
Here, $\mathbf{E}_{b}$ is the radiation pattern for sub-array $b$, when four antenna elements of that sub-array are driven with an amplitude and progressive steering phases, while the remaining 32 antenna elements of the $6\times6$ array are left unexcited. $\Delta x_{b}, \Delta y_{b}$ are displacements of the sub-array from its position in the $6\times6$ to its position in the large array. The phase of the antenna elements within the $2\times2$ sub-array is obtained from the $6\times6$ array. The first term of Eq.~\eqref{eq:phase} is the geometric phase arising from the difference in distance between antenna elements across the array. The remaining terms, $\delta_{x}$ and $\delta_{y}$,
are the element steering phases.

\subsection{CNN-based Residual U-Net Model}
RaPID determines the radiation pattern in null regions using a CNN-based Residual U-Net~\cite{UNet} ML model. Fig.~\ref{fig:main}(a) depicts the high-level architecture of a symmetric four-level residual encoder–decoder U-Net. The input channels to the model are as follows:
\begin{itemize}[topsep=0pt, itemsep=2pt, leftmargin=*]
    \item \textit{Analytical Radiation Pattern:} The ideal analytic radiation pattern that disregards mutual coupling.
    \item \textit{Physics-based Composition:} Physics-composed radiation pattern.
    \item \textit{Mutual-Coupling Signature:} An array-size-invariant channel that encodes the mutual coupling effect at a $2\times2$ scale.
    \item \textit{Steering Phases:} Scalar values that define the beam direction along X and Y axes.
    \item \textit{Mutual Coupling Gap:} Encodes the mutual coupling effect between the physics-composed and analytic radiation patterns. 
\end{itemize}

\begin{table}[t]
\centering
\footnotesize
\caption{Comparison of HFSS simulation time (h) between RaPID and conventional ML-based methods to generate training data at each array size. RaPID reuses the $6\times6$ set, so its cost is fixed.}
\label{tab:gentime}
\begin{tabularx}{\columnwidth}{@{}l Y Y@{}}
\toprule
& \multicolumn{2}{c}{\textbf{Training data generation time (h)}} \\
\cmidrule(lr){2-3}
\textbf{Array size} & \textbf{Conventional~\cite{CNN_basic}} & \textbf{RaPID} \\
\midrule
$6\times6$\,(training) & 3.24   & 3.24 \\
$8\times8$             & 3.70   & 3.24 \\
$12\times12$           & 5.72   & 3.24 \\
$16\times16$           & 11.70  & 3.24 \\
$20\times20$           & 13.64  & 3.24 \\
$24\times24$           & 66.02  & 3.24 \\
$28\times28$           & 179.12 & 3.24 \\
\bottomrule
\end{tabularx}
\end{table}

Two architectural features that enable the Residual U-Net to reconstruct the radiation pattern in the null regions are \textit{``skip connections"} and a \textit{``self-attention bottleneck"}. Skip connections carry each encoder level's features directly to the matching decoder level. These connections are needed because the encoder's repeated down-sampling discards high-resolution spatial detail in the null regions. %The skip connections restore it, feeding each encoder level's features to the decoder level operating at a matching resolution.
The skip connections restore the spatial detail, re-injecting the uncompressed encoder features during up-sampling. This enables the decoder to construct the radiation pattern precisely, rather than regenerating it from a coarse summary.

Additionally, self-attention compensates for a structural limitation of CNNs: limited global context. The radiation in the null region on one side of the pattern could be tied to a sidelobe structure elsewhere. As a result, the predicted radiation in one region stays consistent with the rest of the pattern. Self-attention is applied at the bottleneck, where the feature maps are smallest, since the cost of global context increases rapidly with an increase in the number of features.

The CNN model terminates into four parallel heads, each responsible for a distinct feature of the radiation pattern. 1) The bulk correction head that produces the overall radiation pattern in the null region. 2) A null-refinement head that improves the pattern prediction in the deeper null regions. 3 \& 4) The elevation and azimuth sidelobe correction heads, which give explicit control over sidelobe levels in each respective plane. The four spatial head results are summed based on their learned weights to give the radiation pattern prediction in the null region.

\subsection{Dataset Generation}
The training dataset is designed to uniformly cover the antenna steering space while minimizing the computational cost of excitation synthesis. The antenna elements are copper microstrip patches on an FR4-epoxy~\cite{djordjevic2001fr4} substrate, operating at 2.4~GHz with a $\lambda/2$ (62.5~mm) center-to-center spacing on a uniform square lattice. The steering directions are sampled over the desired angular range ($0^\circ \le \theta \le 60^\circ$, $-180^\circ \le \phi \le 180^\circ$). Sampling uniformly over azimuth and elevation angles on a Cartesian grid results in an uneven hemisphere surface distribution. Therefore, Lloyd's algorithm~\cite{Lloyd1982Least} is used to construct a Centroidal Voronoi Tessellation (CVT)~\cite{Du1999Centroidal} consisting of approximately equal-area, hexagon-like cells over the steering domain. In a CVT, each seed
% , shown by the red markers in Fig.~\ref{fig:cvt_sampling}
coincides with the centroid of its associated Voronoi cell. These spatially balanced seeds partition the steering domain into local neighborhoods, allowing the excitation solution optimized at each seed to be reused as an initial guess for nearby samples and thereby reducing the cost of repeated phase optimization. 
The resulting dataset consists of paired steering parameters, optimized excitation phases, and corresponding radiation patterns, which are subsequently used for surrogate-model training.

\section{Evaluation}
\begin{table}[t]
\centering
\caption{Qualitative comparison of RaPID against SOTA approaches.}
\label{tab:surrogate_comparison_single}
\footnotesize
\setlength{\tabcolsep}{2.5pt} 
\begin{tabularx}{\columnwidth}{X c c c c}
\toprule
\textbf{Capability / Feature} & 
\textbf{Global} & 
\textbf{Element} & 
\textbf{Phys.} & 
\textbf{RaPID} \\
& \textbf{ML}~\cite{kim2020deep} & \textbf{AEP}~\cite{wu2021machine} & \textbf{Guided}~\cite{LiZhang2026} & \textbf{(Ours)} \\
\midrule
EM Simulation Speedup        & \checkmark & \checkmark & \checkmark & \checkmark \\
\addlinespace
Arbitrary Size Scalability   & $\times$   & \checkmark & $\times$   & \checkmark \\
\addlinespace
Zero-Shot Target Scaling     & $\times$   & \checkmark & $\times$   & \checkmark \\
\addlinespace
High-Dynamic-Range Nulls     & $\times$   & $\times$   & $\times$   & \checkmark \\
\addlinespace
Corner/Edge Mutual Coupling  & $\times$   & $\times$   & \checkmark & \checkmark \\
\addlinespace
Hybrid Physics-ML Pipeline   & $\times$   & $\times$   & $\times$   & \checkmark \\
\bottomrule
\end{tabularx}
\end{table}

% \begin{table}[t]
% \centering
% \footnotesize
% \caption{Training-data generation time vs.\ full-pattern MAE on a $20\times20$
% array.}
% \label{tab:sota_mae_20}
% \setlength{\tabcolsep}{6pt}
% \begin{tabular}{@{}l cc@{}}
% \toprule
% \textbf{Method} & \textbf{Data generation time (h)} & \textbf{MAE (dB)} \\
% \midrule
% BO-CNN~\cite{zhang2025DNN} & 13.64 & 42.46 \\
% CV-GNN~\cite{jin2022cvgnn}   & 13.64 & 22.40 \\
% \textbf{RaPID (ours)}        & \textbf{3.24} & \textbf{3.58} \\
% \bottomrule
% \end{tabular}
% \end{table}
\begin{table}[t]
\centering
\footnotesize
\caption{Training-data generation time vs.\ full-pattern MAE on a $28\times28$ array.}
\label{tab:sota_mae_20}
\setlength{\tabcolsep}{4pt}
\resizebox{\columnwidth}{!}{%
\begin{tabular}{@{}l cccc@{}}
\toprule
 & \textbf{BO-CNN} & \textbf{CV-GNN} & \textbf{IDM-NN} & \textbf{RaPID} \\
 & \cite{zhang2025DNN} & \cite{jin2022cvgnn} & \cite{onat2024} & (ours) \\
\midrule
$28\times28$ training data & 1,575 & 1,575 & 1,575 & \textbf{0} \\
Data gen.\ time (h) & 179.1 & 179.1 & 179.1 & \textbf{3.24} \\
MAE (dB) & $13.97 \pm 0.12$ & $7.30 \pm 1.06$ & $4.22 \pm 0.59$ & $\mathbf{3.65 \pm 0.11}$ \\
\bottomrule
\end{tabular}}
\end{table}

\begin{table}[t]
\centering
\caption{Ablation: null-region (below $-20$\,dB) MAE across array scales, mean of three seeds.}
\label{tab:ablation_null}
\footnotesize
\setlength{\tabcolsep}{5pt}
\begin{tabular}{M{32mm}M{9mm}M{9mm}M{9mm}M{9mm}}
\toprule
\textbf{Study} & $\mathbf{8\times8}$ & $\mathbf{16\times16}$ & $\mathbf{20\times20}$ & $\mathbf{28\times28}$ \\
\midrule
\textbf{RaPID} MAE (dB) & \textbf{3.36} & \textbf{3.59} & \textbf{3.72} & \textbf{3.66} \\
w/o Sub-block MAE (dB) & 5.71 & 7.19 & 6.90 & 8.81 \\
w/o Skip Conn. MAE (dB) & 3.47 & 3.76 & 3.83 & 3.83 \\
w/o Multi-head MAE (dB) & 3.38 & 3.64 & 3.76 & 3.70 \\
\bottomrule
\end{tabular}
\end{table}

\begin{figure}[t]
    \centering
    \includegraphics[width=0.85\columnwidth]{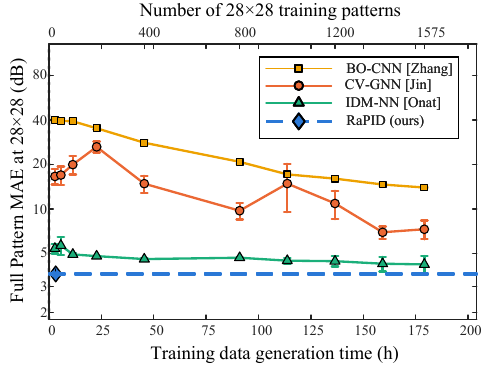}
    \caption{RaPID's zero-shot radiation pattern prediction compared against other SOTA approaches on a $28\times28$ scale.}
    \label{fig:20dB_res}
\end{figure}

Each generated radiation pattern by RaPID is validated against ground-truth data obtained from full-wave simulations in HFSS. %The comparison metric is the Mean Absolute Error (MAE), reported in decibels (dB). 
Our CNN-based ResUNet is trained only on $6\times6$ HFSS radiation patterns (1{,}000 samples, split 80/10/10\% for train/validation/test). These samples are then used in zero-shot generation of arbitrarily large array sizes. The CNN is a four-level residual U-Net with 48 base channels, an eight-head self-attention bottleneck, and 21.1M parameters. It takes a six-channel $181\times360$ input and predicts the residual through dedicated null, E-plane, and H-plane heads. It is trained with the Adam optimizer (learning rate $2\times10^{-4}$, batch size 16) for at most 200 epochs, halving the learning rate when the validation score plateaus and stopping early after 40 epochs without improvement.

\begin{figure}[t]
  \centering
  \includegraphics[width=\columnwidth]{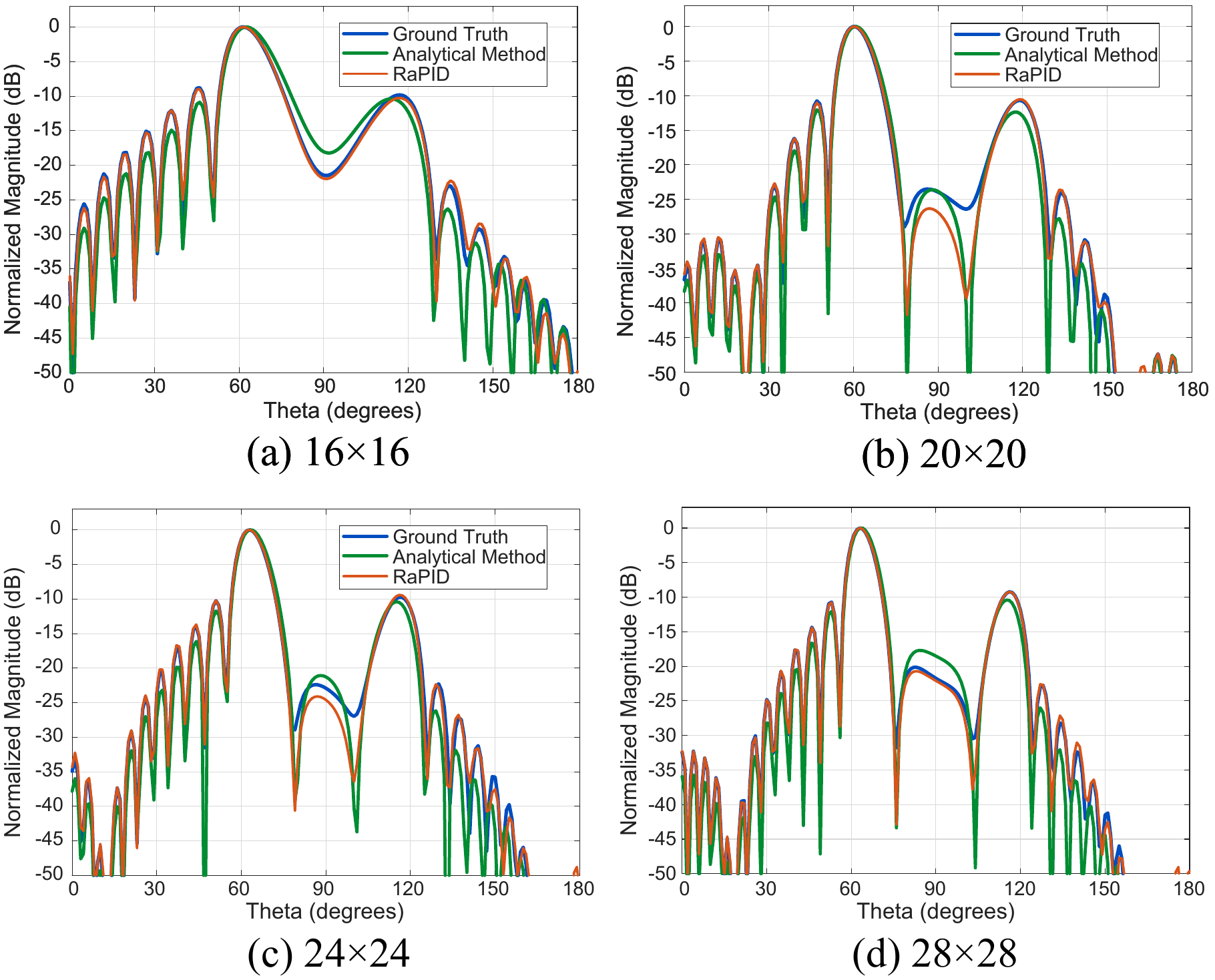}
  \caption{RaPID's zero-shot prediction compared against the full-wave radiation ground truth and an analytical approximation of the radiation pattern~\cite{mathworksArrayFactor}. All radiation patterns are peak-normalized. Four array sizes are depicted: (a) 16$\times$16. (b) 20$\times$20. (c) 24$\times$24 (d) 28$\times$28.}
  \label{fig:results}
\end{figure}

\subsection{Zero-Shot Radiation Pattern Prediction}
RaPID's zero-shot prediction performance is evaluated on planar arrays ranging from $8\times8$ to $28\times28$, despite being trained only on $6\times6$ arrays. Each large array size is tested on 175 samples. As depicted in Fig.~\ref{fig:results}, RaPID's generated radiation patterns match the full-wave ground truth in both the main and null regions for different antenna array sizes. Additionally, RaPID's generated outputs are compared against radiation patterns obtained from an analytical method~\cite{mathworksArrayFactor} that ignores the mutual coupling effect, leading to an inaccurate radiation pattern.

%TODO: Add a citation on conventional approaches both in text and table
\subsection{Simulation Cost of Training-Data Generation}
A distinctive feature of RaPID is that it does not require large-array training data, as it learns exclusively from $6\times6$ simulations. This yields a substantial reduction in the time and compute needed to build the training set, since simulation cost grows non-linearly with array size. As shown in Table~\ref{tab:gentime}, generating training data for conventional ML-based approaches that do not use physics-based composition~\cite{CNN_basic} would require \textbf{1.2}x -- \textbf{55.3}x more simulation time than generating the $6\times6$ dataset. It is important to note that the reported time to acquire training data accounts for both full-wave simulation time and the post-processing time.

\subsection{SOTA Comparison}
\label{sec:sota} 
Table~\ref{tab:surrogate_comparison_single} qualitatively compares capabilities of RaPID against SOTA methods. The EM simulation speedup with the ability to predict arbitrarily large arrays makes this proposed pipeline unique. RaPID achieves both zero-shot radiation pattern prediction for large array sizes and high accuracy in the deep pattern nulls. 

RaPID is also compared with three recent pattern-prediction approaches on the $28\times28$ array. These are deep-learning models that require target-scale training data: a Bayesian-Optimized CNN (BO-CNN)~\cite{zhang2025DNN}, a Complex-Valued Graph Neural Network (CV-GNN)~\cite{jin2022cvgnn} and a supervised Neural Network-based on Infinitesimal Dipole Modeling (IDM-NN)~\cite{onat2024}. All baselines are re-implemented as published and evaluated on the same held-out $28\times28$ test set with the same full-pattern MAE. As seen in Fig.~\ref{fig:20dB_res} for the three deep-learning models~\cite{zhang2025DNN, jin2022cvgnn, onat2024}, the number of $28\times28$ training patterns are swept from 50 to the full 1{,}575 and the test MAE is recorded at each budget.
Table~\ref{tab:sota_mae_20} reports the full-pattern MAE spread together with the target-scale data each method consumes and the HFSS time needed to generate it across 3 different seeds. At the $28\times28$ scale, RaPID is \textbf{1.2x -- 3.8x} more accurate while consuming at least \textbf{1{,}575} fewer large-array training data samples.

\subsection{Ablation Study}
\label{sec:ablation_study}
We ablate three RaPID components under zero-shot scaling: physics-based composition, multi-head residual branches, and U-Net skip connections. In the physics-based composition ablation, the mutual coupling signature and other auxiliary channels remain available to the network. Table~\ref{tab:ablation_null} reports MAE in null regions ($<$~-20~dB), where the radiation pattern is hardest to predict. Removing the physics-based composition is most damaging: error grows with array size (\textit{e.g.,} 8.81~dB at $28\times28$ vs. 3.66~dB for RaPID). Dropping skip connections or multi-head branches of the CNN-based U-Net changes MAE marginally.

\begin{figure}[t]
    \centering
     \includegraphics[width=0.8\columnwidth]{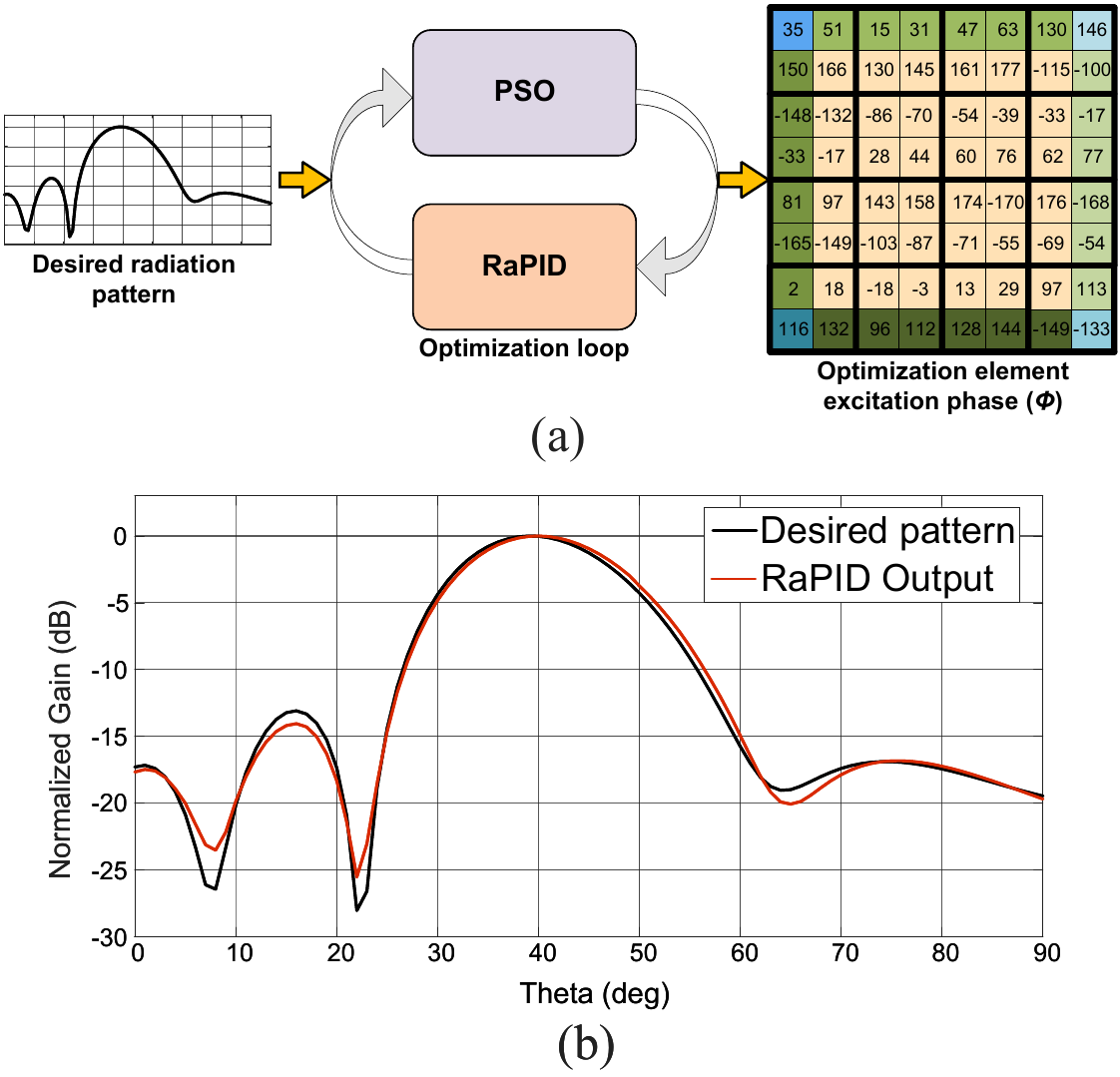}
    \caption{Desired vs RaPID's output radiation pattern when RaPID is used as a surrogate model for optimization of antenna excitations.}
    \label{fig:surrogate_res}
\end{figure}

\subsection{Antenna Array Design using RaPID as a Surrogate Model}
In antenna radiation pattern synthesis, a desired radiation pattern is provided as input, and the element excitations required to produce that pattern should be determined. To show the functionality of RaPID in antenna array design as a surrogate model, we embed it in a Particle-Swarm Optimizer (PSO)
% ~\cite{pso} 
to determine the antenna element excitations of an 8$\times$8 array. The design variables for the optimizer are the excitations of antenna elements. While the amplitude is held uniform, the phase of the antenna elements are varied. The PSO works towards driving all sidelobes below a ceiling. The final optimized antenna excitation is then simulated in HFSS for validation. Fig.~\ref{fig:surrogate_res}(a) depicts the optimization flow with the exact optimized element excitations ($\phi$) for this specific desired radiation pattern. Fig.~\ref{fig:surrogate_res}(b) illustrates the desired radiation pattern and the output of PSO using RaPID as the surrogate model. As shown, the output closely follows the desired pattern, demonstrating RaPID’s high accuracy.

\section{Conclusion}
In this work, we introduce RaPID, an open-source physics-informed surrogate model that performs zero-shot prediction of radiation patterns for arbitrarily large two-dimensional phased array antennas. RaPID consists of two complementary stages: a physics-based composition that reconstructs the main beam region, and a CNN-based model that predicts the radiation pattern in the null regions. RaPID's zero-shot prediction performance is tested on planar array sizes ranging from $8\times8$ to $28\times28$. RaPID uses only $6\times6$ array data for physics composition and ML training. Therefore, RaPID needs 55.3x less time to generate training data to predict radiation patterns at a $28\times28$ scale than conventional approaches. Also, RaPID achieves 1.2x -- 3.8x higher accuracy while using 1{,}575 fewer large-array training data than the SOTA methods.

\section*{Acknowledgment}
This research was supported by the U.S. National Science Foundation (NSF) through the Verticals-enabling Intelligent Network Systems (VINES) program under Grant Nos. 2548810 and 2548813, as well as by the U.S. Department of Energy (DOE) through the Genesis Program under Grant No. DE-SC0026823. The authors also thank Shayan Gandhi and Chinwuba Nwokoye for their contributions to this research through the NSF Research Experiences for Undergraduates (REU) program under Grant No. 2349129.

% \newpage

\end{document}